\documentclass[sigconf,natbib=false]{acmart}

\usepackage{tabularx}
\usepackage{makecell}
\usepackage{multirow}
\usepackage{booktabs}
\usepackage{dsfont}
\usepackage{pifont}

\newcommand{\cmark}{\ding{51}}
\newcommand{\xmark}{\ding{55}}

\AtBeginDocument{%
  }

\copyrightyear{2027}
\acmYear{2027}
\setcopyright{cc}
\setcctype{by}
\acmConference[SAC '27]{The 42nd ACM/SIGAPP Symposium on Applied Computing}{April 05--09, 2027}{Gwangju, Republic of Korea}
\acmBooktitle{The 42nd ACM/SIGAPP Symposium on Applied Computing (SAC '27), April 05--09, 2027, Gwangju, Republic of Korea}
\acmDOI{10.1145/3863959.3873460}
\acmISBN{979-8-4007-3136-5/2027/04}

\RequirePackage[
  datamodel=acmdatamodel,
  style=acmnumeric,
  ]{biblatex}
\begin{document}

\title{RL4BEM: a Reinforcement Learning Framework for \\ Building Energy Management}
\renewcommand{\shorttitle}{RL4BEM}

\author{Tiziano Tezze}
\affiliation{
    \institution{University of Verona}
    \city{Verona}
    \country{Italy}
}
\email{tiziano.tezze@univr.it}

\author{Alessandro Farinelli}
\affiliation{
    \institution{University of Verona}
    \city{Verona}
    \country{Italy}
}
\email{alessandro.farinelli@univr.it}

\author{Alberto Castellini}
\affiliation{
    \institution{University of Verona}
    \city{Verona}
    \country{Italy}
}
\email{alberto.castellini@univr.it}

\renewcommand{\shortauthors}{T. Tezze et al.}

\begin{abstract}
\emph{Hybrid energy systems}, such as multi-source heat pumps, can improve HVAC and Building Energy Management (BEM) efficiency by exploiting renewable energy sources. However, their availability may depend on several variable conditions, such as weather, which introduce substantial uncertainty. Reinforcement Learning (RL) can address this challenge by learning adaptive control policies that respond to changing operating conditions while improving occupant comfort and reducing energy and maintenance costs. Yet, dedicated environments for developing and benchmarking RL methods in HVAC and BEM remain limited. We address this gap with \emph{Reinforcement Learning for Building Energy Management (RL4BEM)}, a modular framework for designing, implementing, and evaluating RL-based BEM strategies. RL4BEM is compatible with standard RL algorithms, environments, and libraries, and provides an extensible interface for integrating custom Python-implemented systems with EnergyPlus, enabling physically grounded evaluation across residential buildings and operating conditions. As a proof of concept, we introduce \textit{Living Lab}, an environment based on the real-world case study. Living Lab is equipped with a multi-source heat pump and thermal battery. The RL agent generates the required thermal load, selects the most suitable heat source, and regulates battery operation to maintain a user-defined comfort level. Experimental results demonstrate the potential of RL4BEM for developing and evaluating RL-based BEM controllers against rule-based strategies to exploit multiple available resources across complex device configurations and weather conditions.
\end{abstract}

\maketitle
\section{Introduction}

\begin{figure}
    \centering
    \includegraphics[width=0.8\linewidth]{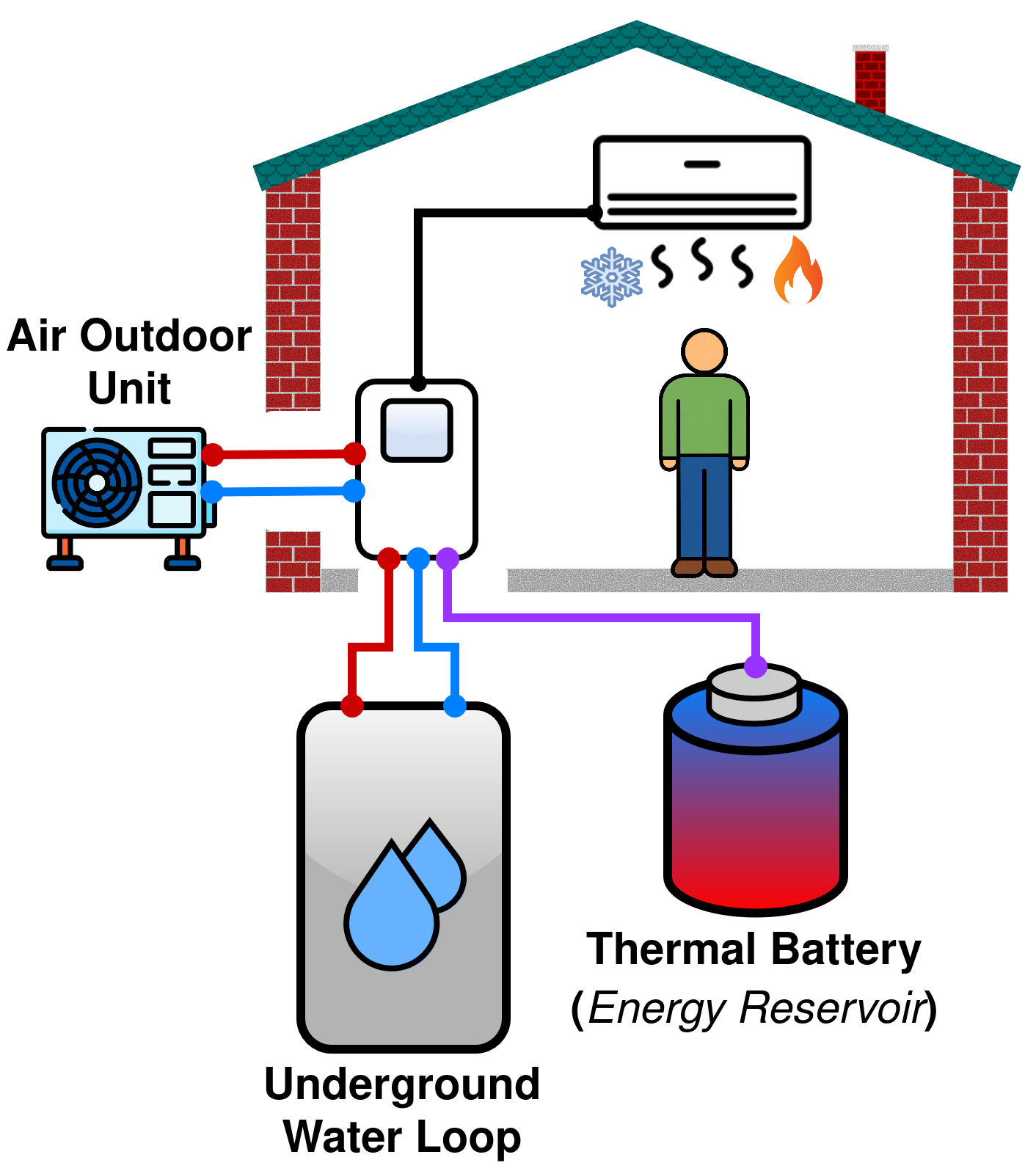}
    \caption{Living Lab model. A multi-source heat pump exchanges heat with either the outdoor air or the ground through a subterranean water loop to generate thermal load for space cooling/heating. Optionally, thermal energy can be stored in a thermal battery as reservoir for further usage.}
    \Description{Living Lab model diagram.}
    \label{fig:livinglab_model}
\end{figure}

Heating, Ventilation and Air Conditioning (HVAC) systems in residential buildings are the main contributors to the continuously growing share of global electricity demand \cite{iea2026ger}. Consequently, HVAC systems design is evolving to promote the development of efficient devices. For instance, \emph{multi-source heat pumps} (MSHPs) are units capable of switching between multiple thermal sources, such as ambient air and underground water loops, which are currently emerging as a solution for preserving high performance across a wide range of operating conditions \cite{noye2022gshp}. These tools can be paired with thermal batteries, photovoltaic (PV) panels, and electric batteries. However, their potential is restricted by the lack of control strategies that can exploit this \emph{source flexibility} in real time, accounting for environmental uncertainty.

Reinforcement Learning (RL) is emerging as a promising alternative to rule-based and Model Predictive Control (MPC, \cite{garcia1989mpc}) for Building Energy Management (BEM), since it allows for learning policies directly from interaction with building environments \cite{nagy2023tenquestions}. A substantial body of work has applied RL to heat pump control, with tasks ranging from flow-rate regulation \cite{demriel2025drlforhp} to high-level planning \cite{demirel2026llm}, achieving remarkable results in comfort and efficiency metrics. However, the literature has so far focused on \emph{single source} systems, and there is a lack of simulation tools usable by RL practitioners to evaluate RL methodologies on multi-source and renewable energy systems.

The availability of simulation environments for the design and benchmark of RL methods - e.g., new RL algorithms, sim-to-real, and safe RL strategies \cite{BianchiJAIR_2025,Bianchi_ICML_2024} - is crucial. In the field of BEM, existing platforms fall into two main categories. The first prioritizes the \emph{flexibility} of custom system implementation at the cost of limited thermal dynamics: CityLearn \cite{nweye2025citylearn} decouples device modeling from dynamics simulation with data-driven models, limiting transferability to buildings and climates outside the training distribution. The second prioritizes \emph{general dynamics} at the cost of system choice: environments such as Sinergym \cite{campoy2025sinergym} and BuildingGym \cite{dai2025buildinggym} expose a Gymnasium-compliant interface \cite{towers2026gymnasium} over EnergyPlus \cite{crawley2001energyplus} for sound and general thermal behavior simulation, but require controllable devices to be declared in the building description, which requires domain-specific knowledge that can be abstracted through more flexible models. Between these two extremes, other tools \cite{blum2021boptest,zhang2024constrainedrl} further highlight the trade-off: standardized, accurate simulation tied to fixed HVAC systems or fast, simplified thermal dynamics tied to a single device. No platform however combines industry-standard, general thermal simulation with the room for prototyping novel, multi-source control systems.

This work presents \textbf{RL4BEM}\footnote{Code available at: \url{https://github.com/Tr3itz/RL4BEM}}, a framework supporting the design and evaluation of \emph{Reinforcement Learning control strategies for Building Energy Management}. RL4BEM provides the RL community with a framework \emph{at the right abstraction level} for designing, implementing, and evaluating next-generation RL methods for multi-source and renewable energy systems in the context of BEM. It is a Gym-like, EnergyPlus-compatible RL environment that separates device implementation from building modeling: HVAC systems and support devices are implemented in Python and interact with a building simulated via EnergyPlus solely through generated thermal loads. This allows the definition of novel systems, including multi-source HVAC, at whichever level of abstraction device-specific knowledge supports, while operating against thermal dynamics that are portable across buildings and meteorological conditions. Our contributions are:
\begin{itemize}
    \item We define and release the code \textbf{RL4BEM}, a modular and equipment-agnostic framework that decouples the implementation of HVAC and energy-storage devices from EnergyPlus building models, enabling the prototyping of novel multi-source and renewable-energy systems in Python.

    \item We evaluate RL4BEM through case studies on building models inspired by the real-world Living Lab, comparing PPO, SAC, TD3, and a rule-based controller across comfort, consumption, source utilization, and adaptability. The results demonstrate the framework's usefulness for benchmarking RL-based BEM strategies, that would not be reproducible in state-of-the-art frameworks.
\end{itemize}
\section{Related Work}
\label{sec:related}

We review related work from two perspectives relevant to RL4BEM:
\emph{(i)} simulation environments for benchmarking RL in BEM; and \emph{(ii)} RL approaches
for heat-pump control and renewable-energy management.

\subsection{RL Environments for BEM}
\label{sec:related_envs}

\begin{table}
    \centering
    \begin{tabular}{c|c|c|c}
        \toprule
        \textbf{Environment} &
        \thead{\textbf{Dynamics}\\\textbf{Backend}} &
        \thead{\textbf{Equipment-}\\\textbf{agnostic}} &
        \textbf{Multi-source} \\
        \midrule
        \emph{CityLearn} \cite{nweye2025citylearn} & LSTM & \cmark & \xmark \\
        \emph{Sinergym} \cite{campoy2025sinergym} & EnergyPlus & \xmark & \xmark \\
        \emph{BuildingGym} \cite{dai2025buildinggym} & EnergyPlus & \xmark & \xmark \\
        \emph{BOPTEST} \cite{blum2021boptest} & Modelica & \xmark & \xmark \\
        \midrule
        \textbf{\emph{RL4BEM}} & \textbf{EnergyPlus} &
        \textbf{\cmark} & \textbf{\cmark} \\
        \bottomrule
    \end{tabular}
    \caption{Comparison of RL environments for BEM.}
    \label{tab:related_envs}
\end{table}

\emph{CityLearn} \cite{nweye2025citylearn} is a widely adopted benchmark
for demand satisfaction and grid-interactive energy management. It formulates
control as a multi-agent Markov Decision Process (MDP) over devices distributed
across multiple buildings. To support portability across buildings and
climates, CityLearn represents thermal dynamics using pre-trained LSTM
models rather than a first-principles simulator. This facilitates novel
system prototyping, but ties the dynamics to the building profiles used for
training. In contrast, RL4BEM combines equipment-agnostic device modeling
with physics-based EnergyPlus dynamics and supports multi-source equipment.

\emph{Sinergym} \cite{campoy2025sinergym} and
\emph{BuildingGym} \cite{dai2025buildinggym} adopt architectures close to
RL4BEM. Both couple Gymnasium-compatible interfaces with EnergyPlus through
its Python API, providing physically grounded dynamics transferable across
buildings and climates. However, controllable equipment must be declared in
the building's EnergyPlus JSON (epJSON) or Input Data File (IDF) model before training, which requires device-specific knowledge that goes beyond its functioning, which can be abstracted through more flexible models.
\begin{comment}
Their demonstrated
environments also primarily control HVAC temperature setpoints, leaving
EnergyPlus equipment models to estimate the loads required to meet the
target. Although lower-level actuators can be exposed, the corresponding
equipment must still exist in the building model.
\end{comment} 
Thus, unlike RL4BEM, these
frameworks do not directly decouple novel device-level systems from the
building description.

\emph{BOPTEST} \cite{blum2021boptest} similarly prioritizes reproducible and standardized
benchmarking over device flexibility. It provides predefined test cases
pairing buildings, simulated through Modelica
\cite{eqlmvist1999modelica}, with fixed HVAC configurations, therefore, not supporting controllable equipment implemented independently of the building model.

\begin{comment}
This supports
reproducible controller comparison, but does not provide RL4BEM's
flexibility for implementing arbitrary Python-based equipment independently
of the building model, including multi-source HVAC systems with
agent-selected sources.
\end{comment}

Table~\ref{tab:related_envs} summarizes the main features of these environments. Existing
platforms, therefore, reflect a trade-off: frameworks with general,
physically grounded dynamics typically tie equipment to the building model,
whereas frameworks that decouple device modeling generally rely on learned
or simplified dynamics. RL4BEM addresses this gap by \emph{implementing HVAC
systems and support devices in Python, and coupling them to an unmodified
EnergyPlus building solely through generated thermal loads.} New equipment
can therefore be prototyped independently, while the building response
remains governed by EnergyPlus.

\subsection{RL for Heat Pump Control and RES}
\label{sec:related_hp}

Beyond environment design, another line of work applies RL to
\emph{heat-pump control} and, more broadly, to the management of
\emph{renewable energy sources} (RES) in building energy management
systems.

Nagy et al. \cite{nagy2023tenquestions} survey open challenges for RL in
BEM and identify heat-pump control as a major application area. Zhang et
al. \cite{zhang2024constrainedrl} formulate air-source heat-pump control as
a constrained RL problem for enforcing comfort-related safety bounds, but
evaluate it using a lightweight, purpose-built simulation model. Langer and
Volling \cite{langer2022rlapproach} jointly optimize a heat pump and
photovoltaic system for home energy management, focusing on a single
thermal source and on-site renewable generation. Demirel et al. study both
deep RL for residential heat-pump operation
\cite{demriel2025drlforhp} and LLM-guided RL for heat-pump control in smart
buildings \cite{demirel2026llm}. 
\begin{comment}
Raisch et al.
\cite{raisch2025gentl}, in contrast, propose a transfer-learning model for
building thermal dynamics rather than a control policy or benchmark
environment.
\end{comment}

More broadly, RL has been applied to RES-aware building energy management,
as surveyed by Zuccotto et al. \cite{zuccotto2024rlsustain}. Michailidis
et al. \cite{michadilis2025rlres} review RL-based BEMS research from 2015
to 2025 and report increasing use of actor-critic and multi-agent methods
for coordinating renewable generation, storage, and demand-side
flexibility. Pinto et al. \cite{pinto2022enhancing} formulate the
management of four grid-interactive buildings with photovoltaic and
thermal-energy storage systems as a multi-agent RL problem. Zhang et al.
\cite{zhang2022comparison} and Wang et al. \cite{wang2023comparison}
survey and compare RL with Model Predictive Control for building-energy
optimization under increasing renewable penetration, reporting that RL can
be competitive with or superior to MPC when sufficient interaction data
are available. Madani et al. \cite{madani2025sustainable} combine cost,
emissions, comfort, and peak-load objectives in an RL-based demand-response
framework for commercial buildings.

Across this literature, control formulations generally target a single
thermal source. The agent regulates one heat pump, possibly alongside
photovoltaic generation or thermal storage, but does not select or allocate
thermal load across multiple sources. This gap also persists in work on
ground-source systems. Noye et al. \cite{noye2022gshp} review AI-based
control strategies for ground-source heat pumps and highlight the need for
autonomous and adaptive control, but report no RL formulation for hybrid
operation between a ground loop and a secondary source such as ambient air. RL4BEM addresses this gap through an \emph{EnergyPlus-compatible environment} formulation in which an RL agent jointly controls a multi-source heat pump and thermal storage while dynamically selecting the active source. The formulation explicitly
allocates operation between air and underground sources, while the device model is implemented independently of the building description.
\section{Methodology}
\label{sec:methodology}
With RL4BEM we introduce a modular and equipment-agnostic framework that decouples the implementation of custom devices from EnergyPlus building models. We provide a multi-source HVAC control framework compatible with Gymnasium (Section \ref{sec:framework}), together with reference implementations of devices (Section \ref{sec:firsttools}) inspired by the work on CityLearn \cite{nweye2025citylearn}. These device models are illustrative rather than prescriptive: the framework only requires a device to map the agent's action to a thermal load and an electricity consumption, so any of them can be replaced by a higher-fidelity, data-driven, or manufacturer-specific alternative without modifying the building model or the simulation service.

\subsection{Framework}
\label{sec:framework}
\begin{figure}
    \centering
    \includegraphics[width=0.9\columnwidth]{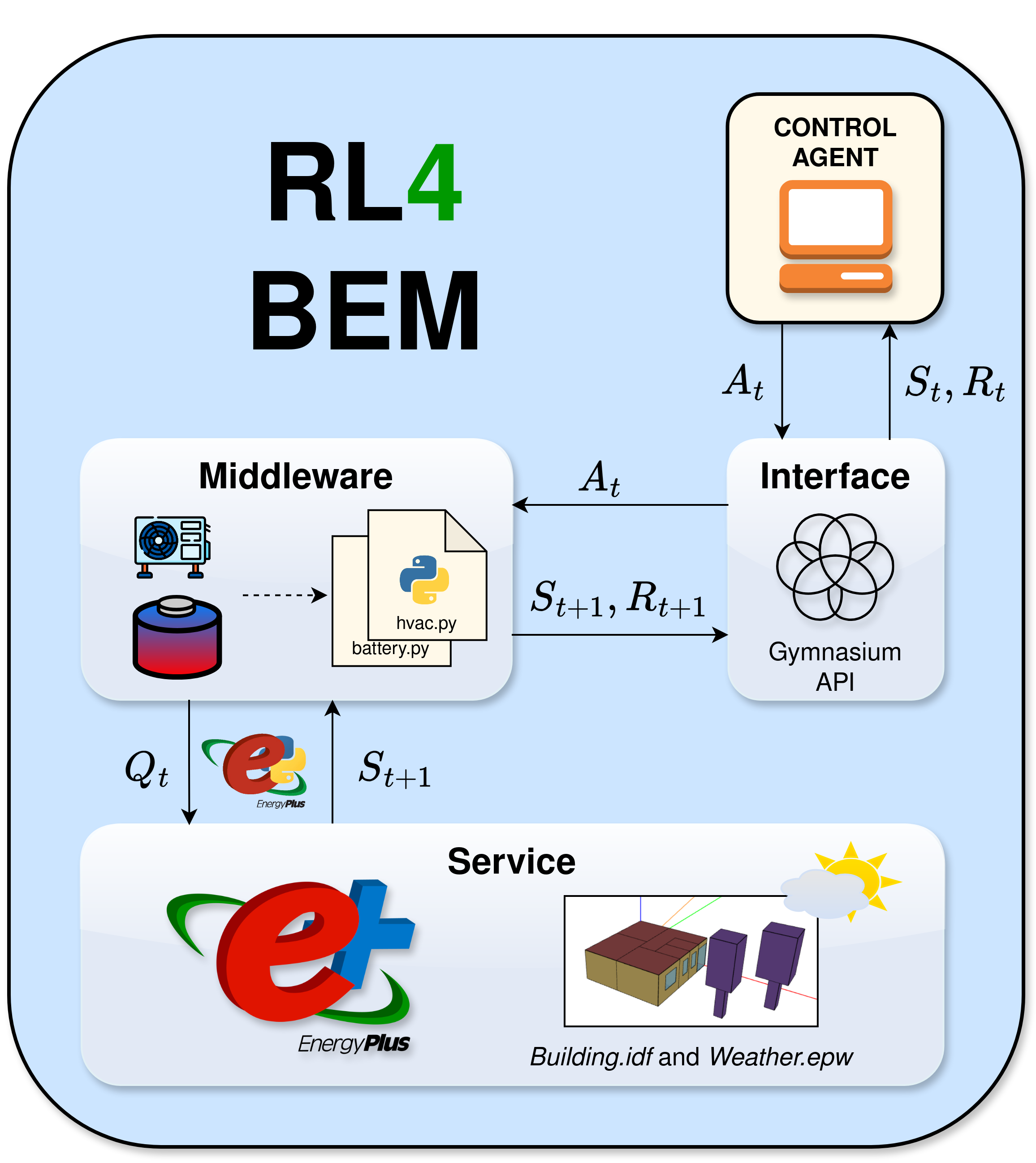}
    \caption{RL4BEM architecture. The interface layer exposes a Gymnasium-compliant API to the control agent; the middleware layer extracts thermal loads $Q_t$ from actions $A_t$ and manages queue-based synchronization; the service layer runs the EnergyPlus process that simulates building thermal dynamics.}
    \Description{RL4BEM software structure.}
    \label{fig:env_structure}
\end{figure}

RL4BEM exposes a Gymnasium-compatible interface through which agents
control Python-implemented HVAC and storage devices. The architecture separates agent
interaction, device-level energy modeling, and building thermal
simulation into three layers: \emph{interface}, \emph{middleware}, and \emph{service}
(Figure~\ref{fig:env_structure}). The \textbf{interface} layer exposes the environment to the control
agent through the Gymnasium API~\cite{towers2026gymnasium}. The
\textbf{middleware} layer implements custom HVAC and support devices,
converts agent actions into physical quantities, and manages
communication with the simulation engine. The \textbf{service} layer
runs the EnergyPlus process and simulates the building thermal dynamics. 

Actions generated by the agent are converted by the middleware into electricity consumption and thermal energy according to the
implementation and technical specifications of each device. The
middleware and EnergyPlus communicate through two queues: an
\emph{action queue}, which stores generated thermal loads, and an
\emph{observation queue}, which stores simulation results. At each
EnergyPlus simulation timestep, the service layer retrieves the pending
load from the action queue, applies it through the corresponding handle
exposed by the EnergyPlus Python API, reads the resulting output
variables, and places the new observation in the observation queue. The interaction is exposed through a standard MDP-style Reinforcement Learning interface, making the process interpretable for developers of RL tools. Since the observation space does not expose all
internal thermal states of EnergyPlus, the resulting control problem may
be partially observable from the agent's perspective.

To launch an EnergyPlus process, RL4BEM requires an \emph{Input Data File} (IDF) describing the building geometry, materials,
handles, and output variables, and an \emph{EnergyPlus Weather} (EPW)
file describing the location's weather conditions. The IDF does not
need to include the description of controllable equipment. Consequently, new devices,
including multi-source HVAC systems, can be prototyped in the middleware
independently of the building-specific EnergyPlus model. 

\subsection{Energy Management Devices}\label{sec:firsttools}
In the following, we provide a description of the devices provided within the first release of RL4BEM. Future releases will expand the pool of devices available for the configuration of the environment. Nevertheless, the available system provides a template to map the agent's action to a thermal load and an electricity consumption, and the framework supports the implementation of user-defined devices.

\subsubsection{Multi-source Heat Pump}
\label{sec:mshp}

RL4BEM currently adopts a \emph{Multi-Source Heat Pump} (MSHP) as its
HVAC system. The MSHP is modeled as an air- and water-to-air heat pump
that exchanges heat with either outdoor air or the ground through a
subterranean water loop (Figure~\ref{fig:livinglab_model}). The chosen mathematical model is
based on the Carnot ideal refrigeration cycle. The coefficient of performance for cooling and heating at timestep $t$ is computed as:
\begin{align}
    \mathrm{COP}_{t} = \begin{cases}
        \frac{T_{\mathrm{target}}}
    {T_{t}^{\mathrm{source}}-T_{\mathrm{target}}} &\textrm{\small if cooling}, \\
    \frac{T_{\mathrm{target}}}
    {T_{\mathrm{target}}-T_{t}^{\mathrm{source}}} &\textrm{\small if heating},
    \end{cases}
    \label{eq:cop}
\end{align}
where $T_t^{\mathrm{source}}$ is the temperature of the selected thermal
source, while $T_{\mathrm{target}}$ is the constant system-level target
temperature for space cooling or heating.

The MSHP is controlled by two continuous actions,
$(a_t^{\mathrm{HP}},a_t^{S})\in[0,1]^2$. The former determines the
fraction of nominal electrical power used by the heat pump, whereas the
latter is mapped to a binary selection of the thermal source. The thermal energy generated by the heat pump
during one control timestep is:
\begin{align}
    Q_t =
    \Big(a_t^{\mathrm{HP}} P_{\mathrm{nom}}^{\mathrm{HP}}\Big)
    \times
    \eta_{\mathrm{HP}} \times
    \mathrm{COP}_t,
    \label{eq:thermal_load}
\end{align}
where $P_{\mathrm{nom}}^{\mathrm{HP}}$ is the nominal electrical power and $\eta_{\mathrm{HP}}$ is the
technical efficiency (see Subsection \ref{sec:mdp} for a numerical example).

Although the source-control action is continuous, it is mapped to a
binary source-selection decision using a threshold of $0.5$:
\begin{align}
    T_t^{\mathrm{source}}
    =
    \begin{cases}
        T_t^{\mathrm{air}} & a_t^{S}\geq 0.5,\\
        T_t^{\mathrm{loop},z} & a_t^{S}<0.5,
    \end{cases}
    \label{eq:hp_source}
\end{align}
where $T_t^{\mathrm{air}}$ is the outdoor dry-bulb temperature and
$T_t^{\mathrm{loop},z}$ is the ground-side temperature at depth $z$ seen by the heat pump. While the former variable comes from EnergyPlus weather simulation, the latter is tied to how the water loop and its interaction with the device are modeled.

We model the water loop as a single vertical borehole. Heat conduction through the soil is linear, so the underground temperature measured at timestep $t$ depends on the superposition of the responses to past constant loads transferred to the ground \cite{eskilson198borehole}. This perturbation is calculated as: 
\begin{align}
    \Delta T_t^\mathrm{loop} = \frac{1}{2\pi k}\sum_{i=0}^{t-1} Q_i^\mathrm{loop}\left[g\big((t-i)\Delta t\big) - g\big((t-i-1)\Delta t\big)\right],
\end{align}
where $k$ is the soil conductivity, $Q_t^\mathrm{loop}$ is the thermal energy transferred to the loop (Eq. \ref{eq:ground_load}), $\Delta t$ denotes the control timestep duration in seconds ($\Delta t=3600$s in RL4BEM), and $g(\cdot)$ is Eskilson's $g$-function~\cite{eskilson198borehole}, which is practically obtained from a finite line source solution with the \texttt{pygfunction} toolbox~\cite{cimmino2018pygfunction}. The temperature at the heat pump source is finally measured as:
\begin{align}
T_t^{\mathrm{loop},z} = T_{\mathrm{KA}}(z, d_t^{\mathrm{y}}) + \Delta T_{t}^\mathrm{loop} + R_\mathrm{loop}\, Q_t^{\mathrm{loop}},
\end{align}
where $T_{\mathrm{KA}}(z, d_t^{\mathrm{y}})$ is the undisturbed temperature at depth $z$ measured during the day of the year $d_t^\mathrm{y}$ via the Kasuda-Achenbach model \cite{kusuda1965undergroundtemp}, and $R_\mathrm{loop}$ is a resistance coefficient of the borehole accounting for the temperature delta between the circulating fluid and
the borehole wall.

\subsubsection{Thermal Battery}
The thermal battery is modeled as an energy reservoir, that can be charged
by the MSHP and discharged to reduce the thermal energy that must be
generated directly by the heat pump. Our model of this device follows the definition of CityLearn \cite{nweye2025citylearn}. Therefore, we limit the formulation to what is relevant to the RL4BEM energy model.

The battery action is a continuous signal
$a_t^{\mathrm{Th}}\in[-1,1]$. Its values define the ratio of the total capacity of the storage $C_\mathrm{Th}$ to charge (when $a_t^\mathrm{Th} > 0$) with the MSHP,  or discharge (when $a_t^\mathrm{Th} < 0$) to help the heat pump to generate the thermal energy $Q_t$ (Eq. \ref{eq:thermal_load}). At timestep $t$, the result of $a_t^\mathrm{Th}$ is a shift in the energy stored in the reservoir:
\begin{align}
\Delta Q_t^{\mathrm{Th}}
=
\left[
Q_t^{\mathrm{Th}}
-
Q_{t-1}^{\mathrm{Th}}(1-\delta_{\mathrm{Th}})
\right] \times
\begin{cases}
\dfrac{1}{\sqrt{\eta_{\mathrm{Th}}}}
& a_t^{\mathrm{Th}}>0,\\[6pt]
\sqrt{\eta_{\mathrm{Th}}}
& a_t^{\mathrm{Th}}<0,\\[4pt]
0
& a_t^{\mathrm{Th}}=0.
\end{cases}
\label{eq:energy_balance}
\end{align}
where $Q_t^\mathrm{Th}$ is the stored in the battery at timestep $t$, $\delta_\mathrm{Th}$ denotes the capacity loss coefficient over consecutive timesteps, and $\eta_\mathrm{Th}$ is its technical efficiency.

The joint control of the thermal battery and the MSHP induces the generation of thermal energy and the consumption of electricity. The total thermal energy newly produced during timestep $t$ is computed as:
\begin{align}
Q_t^{\mathrm{new}} =
Q_t+\Delta Q_t^{\mathrm{Th}}.
\label{eq:total_thermal_energy}
\end{align}
Eq. \ref{eq:total_thermal_energy} considers the energy drawn from the battery ($\Delta Q_t^\mathrm{Th}<0$) as free energy, therefore not generated at timestep $t$, which helps the overall system to consume less electricity. Consequently, we measure the electrical energy actually consumed at timestep $t$ as: 
\begin{align}
    E_t = \frac{Q_t^\mathrm{new}}{\mathrm{COP}_t}. \label{eq:consumption}
\end{align}

If the MSHP exchanges heat with the ground through the water loop ($a_t^S<0.5$), the generated thermal load is transferred to the borehole and absorbed along its active length $H_b$ according to the formula:
\begin{align}
    Q_t^\mathrm{loop} = \frac{1000}{H_b}\begin{cases} 
    +Q_t^\mathrm{new}\left(1+\frac{1}{\mathrm{COP}_t}\right) & \text{if cooling}, \\[2pt]
    -Q_t^\mathrm{new}\left(1-\frac{1}{\mathrm{COP}_t}\right) & \text{if heating.}
    \end{cases}
    \label{eq:ground_load}
\end{align}

\subsection{A Running Example: The Living Lab Test}
\label{sec:mdp}

Consider a cooling task over the months July-August (typically the hottest period in the northern hemisphere). RL4BEM is provided with a \verb|LivingLabEnvelope.idf| IDF that describes the geometry (surfaces and dimensions) and the materials of the surfaces of the simulated building, together with an EPW file of its geographical location to initialize the EnergyPlus simulation process.

The middleware is configured with a \verb|MultiSourceHeatPump| (Section \ref{sec:mshp}) with $P_\mathrm{nom}^\mathrm{HP}=1.03$\,kWh and $\eta_\mathrm{HP}=0.25$ cooling towards $T_\mathrm{target}=8 \,^\circ$C, paired with: a \verb|FiniteSourceWaterLoop| composed of a vertical borehole with active length $H_b=100$\,m and resistance $R_b=0.1$\,mK/W buried at depth $z=100$\,m surrounded by bare soil with standard conductivity $k=2.0$\,W/(m/K) \cite{kusuda1965undergroundtemp}; a \verb|ThermalBattery| with $C_\mathrm{Th}=2$\,kWh, $\eta_\mathrm{Th}=0.95$ and $\delta_\mathrm{Th}=1e^{-5}$. The control task requires the definition of variables beyond the EnergyPlus output: \verb|SimpleThermostat| and \verb|SimpleOccupancy| classes define static daily schedules with hourly frequency of the indoor temperature setpoint $T_t^\mathrm{set}$ to maintain within a comfort band $\Delta T^\mathrm{b}$, and the occupant count $O_t$, respectively.

This setup illustrates a specific instance of RL4BEM: different building models, device sets, and simulation variables can also be implemented from scratch.

\subsubsection*{\textbf{MDP formalization and RL4BEM functioning}} Once configured, the environment exposes a control problem formalized as a MDP, defined by a state space $\mathcal{S}$, an action space $\mathcal{A}$, a transition function $T(s'\,|\,s, a)$, and a reward function $R(s,a)$. The problem is strictly partially observable, since the state space does not expose all EnergyPlus internal variables; following common practice in RL benchmarks, we refer to the observation vector as the state $S_t$ and to the problem as an MDP. We explain the functioning of RL4BEM by following a single control step $t$ of the Living Lab Test, tracing it through the agent and the framework's three layers.
 
\begin{enumerate}
    \item \emph{(Interface)} The agent perceives the state $S_t \in \mathcal{S}$, retrieved from the observation queue: indoor temperature $T^{\mathrm{in}}_t = 28.0^{\circ}$C, setpoint $T^{\mathrm{set}}_t = 24.0^{\circ}$C with a comfort band $\Delta T^{\mathrm{b}}_t = 2.0^{\circ}$C (hence the indoor temperature is outside the band), occupancy $O_t=2$ people, outdoor temperature $T^{\mathrm{air}}_t = 31.6^{\circ}$C, underground temperature $T_t^{\mathrm{loop, }z} = 22.7^{\circ}$C, battery stored energy $Q_t^\mathrm{Th}=2$ kWh.
    
    \item \emph{(Interface)} The agent sends the action $A_t = (a^{\mathrm{HP}}_t, a^{\mathrm{S}}_t, a^{\mathrm{Th}}_t) = (1.0,\, 0.0,\, -0.5) \in \mathcal{A}$ to the environment: run the heat pump full power and discharge the $50\%$ of the energy stored in the battery, while drawing from the water loop ($a_t^S=0.0$).
    
    \item \emph{(Middleware)} The device models convert $A_t$ into energy quantities. The water-source COP is $18.68$ (Eq. \ref{eq:cop}), so the heat pump generates $Q_t = 4.81$\,kWh (Eq.~\ref{eq:thermal_load}). The battery discharges $\Delta Q_t^\mathrm{Th}\approx-1$ kWh into the system (Eq. \ref{eq:energy_balance}), thus the thermal energy to generate is $Q^{\mathrm{new}}_t = 4.81 - 1.0 = 3.81$\,kWh (Eq. \ref{eq:total_thermal_energy}), which induces a total electricity consumption of $E_t=0.2$\,kWh (Eq. \ref{eq:consumption}). The heat transferred to the ground, $Q_t^\mathrm{loop}=40.14$\,Wh/m (Eq.~\ref{eq:ground_load}), highers the underground temperature in the following steps.
    
    \item \emph{(Service)} The service layer retrieves the thermal energy dedicated to space cooling $Q_t$ from the action queue and applies it to the running EnergyPlus process through the exposed \verb|OtherEquipment| actuator handle. The simulation process will then estimate the impact on the building model. 
    \item \emph{(Service)} The service reads the output variables and places the new state $S_{t+1}$ in the observation queue: $T^{\mathrm{in}}_{t+1} = 25.8^{\circ}$C and $T^{\mathrm{air}}_{t+1} = 33.25^{\circ}$C from EnergyPlus, together with the device variables updated at step 3 (thermal load, battery energy balance, electricity consumption, etc.).
    \item \emph{(Interface)} The interface layer retrieves $S_{t+1}$ and returns it to the agent together with the reward signal $R_{t+1}$ defined according to the control task.
\end{enumerate}

Steps 3--5 sample the transition function $T$, which has no closed form: it is defined implicitly by the device models and the EnergyPlus simulation. The interaction continues until the end of the simulation period, where the environment exposes the \emph{Key Performance Indicators} (\emph{KPI}s, see examples in Section \ref{sec:experiments}) that evaluate the performance of agent in managing the system.
\section{Framework Evaluation: Two Case Studies}
\label{sec:empEval}

We evaluate RL4BEM on the Living Lab setting (see Subsection \ref{sec:mdp}) through two case studies. \emph{Case Study 1} (Section~\ref{sec:case_study1}) tests whether utilizing multiple thermal sources is advantageous: on a cooling task, agents controlling the MSHP alone are compared with agents restricted to a single source, either air or water. \emph{Case Study 2} (Section~\ref{sec:case_study2}) tests the portability of the environment across meteorological conditions and operating modes: a thermal battery is added to the MSHP, and agents are trained on both a cooling and a heating task in different climate zones. In both case studies, we train Proximal Policy Optimization (PPO, \cite{schulman2017proximal}), Soft Actor-Critic (SAC, \cite{haarnoja2018soft}), and Twin Delayed DDPG (TD3, \cite{fujimoto2018addressing}), three standard continuous-control algorithms covering on-policy, off-policy stochastic, and off-policy deterministic actor-critic learning, and compare them against a rule-based controller (RBC) that requires no learning.

The proposed case studies also enforce the positioning of RL4BEM with respect to state-of-the-art frameworks for BEM (Section \ref{sec:related_envs}). The reproducibility of the following experiments is not guaranteed in related tools due to building dynamics that cannot be transferred across operating modes and weather conditions \cite{nweye2025citylearn}, or the lack of ways to model controllable systems without domain-specific knowledge that goes beyond the functioning of devices \cite{campoy2025sinergym, dai2025buildinggym}.

\subsection{Experimental setup}
\label{sec:experiments}

\subsubsection*{\textbf{Simulation Periods}} Each task spans one month of simulation: July 22nd--August 21st for cooling and December 1st--31st for heating. In each task, agents are trained on the first 23 days (July 22nd--August 13th and December 1st--23rd, respectively) and evaluated on the held-out final 8 days (August 14th--21st and December 24th--31st, respectively).

\subsubsection*{\textbf{Performance measures}} To measure the performance of agents, we report a series of \emph{Key Performance Indicators} computed directly by RL4BEM. 

\textbf{Discomfort:} measures the ratio of control time steps in which the recorded indoor temperature exceeds the occupant-defined comfort band:
\begin{align}
    \textrm{Discomfort} = \frac{\sum_{t=0}^T \mathds{1}\{|\Delta T_{t}^{\textrm{in}}| > \Delta T^{\textrm{b}}\, \land\, O_{t} > 0\}}{\sum_{t=0}^T \mathds{1}\{O_t>0\}} \cdot 100 \notag
\end{align}
where $T$ denotes the control time steps duration of the evaluation period, $O_t$ denotes the occupant count, and $\mathds{1}\{\cdot\}$ is an indicator function that returns 1 if the condition is satisfied and 0 otherwise. 

\textbf{Source utilization:} the share of total thermal energy (Eq. \ref{eq:total_thermal_energy}) drawn from each source:
\begin{align}
    \textrm{Air Ratio} &= \frac{\sum_{t=0}^T \mathds{1}\{a_{t}^S >= 0.5\}\cdot Q_t^\mathrm{new}}{\sum_{t_=0}^TQ^{\textrm{new}}_{t}}\cdot 100, \notag \\
    \textrm{Water Ratio} &= \frac{\sum_{t=0}^T \mathds{1}\{a_{t}^S < 0.5\}\cdot Q_t^\mathrm{new}}{\sum_{t_=0}^TQ^{\textrm{new}}_{t}}\cdot 100. \notag
\end{align}

\textbf{Cumulative electricity consumption:} measures the total electrical energy consumed to control the devices: \[\mathrm{Consumption} = \sum_{t=0}^TE_t.\]
All the reported metrics are computed on the evaluation period and reported as mean and standard deviation over 3 training seeds. Reward functions, rule-based controller and KPIs are implemented in the shared code.

\subsubsection*{\textbf{Reward Function}} RL agents directly address KPIs \color{black} by maximizing the following reward function:
    \begin{align}
        R_{t} = -r_{t}^{\textrm{comfort}} + w_1\cdot r_{t}^{\textrm{COP}} - w_2 \cdot r_{t}^{\textrm{Th}}. \label{eq:reward}
    \end{align}
Let $\Delta T_t^\mathrm{in}$ be deviation of the perceived indoor temperature $T_{t}^{\textrm{in}}$ from the user-defined setpoint $T_{t}^{\textrm{set}}$: 
\[
\Delta T_t^\mathrm{in} = \begin{cases}
    T_t^\mathrm{in} - T_t^\mathrm{set} &\textrm{if cooling}, \\
    T_t^\mathrm{set} - T_t^\mathrm{in} &\textrm{if heating}.
\end{cases}
\]
The component $r_{t}^{\textrm{comfort}}$ penalizes $\Delta T_{t}^{\textrm{in}}$ between the perceived raising it to some exponent whether it exceeds the comfort band $\Delta T^{\textrm{b}}$:
    \begin{align}
        r_{t}^{\textrm{comfort}} = \begin{cases}
            (\Delta T_{t}^{\textrm{in}})^l &\textrm{if } \Delta T_{t}^{\textrm{in}} > \Delta T^{\textrm{b}} \\
            \Delta T_{t}^{\textrm{in}} &\textrm{if } 0 \leq \Delta T_{t}^{\textrm{in}} \leq \Delta T^{\textrm{b}} \\
            0 &\textrm{if } -\Delta T^{\textrm{b}} \leq \Delta T_{t}^{\textrm{in}} \leq 0 \\
            |\Delta T_{t}^{\textrm{in}}|^h &\textrm{if } \Delta T_{t}^{\textrm{in}} < -\Delta T^{\textrm{b}} \\
        \end{cases}
        \notag
    \end{align}
with $h > l$ to penalize agents for generating large thermal loads and causing the building to overcool or overheat.

The efficiency term $r_{t}^{\textrm{COP}}$ promotes the generation of thermal energy at high COP:
    \begin{align}
        r_{t}^{\textrm{COP}} =  \frac{Q_t^\mathrm{new}}{E_t}, \notag
    \end{align}
where $Q_t^\mathrm{new}$ is the total generated thermal energy (Eq. \ref{eq:total_thermal_energy}), and $E_t$ is the corresponding electricity consumption (Eq. \ref{eq:consumption}), so that the ratio equals the COP (Eq. \ref{eq:cop}) of the selected source.

The battery term $r_{t}^\textrm{battery}$ is active only when the thermal battery is available, and modules the behavior in managing the reservoir against the energy that needs to be generated for space cooling/heating:
\begin{align}
        r_{t}^{\textrm{Th}} = \mathrm{sign}(\Delta Q_t^\mathrm{Th})(Q_t - \Delta Q_t^\mathrm{Th}). \notag
\end{align}
This component is intended to promote battery discharge as the thermal load increases, while penalizing reservoir charging if energy is already available for space cooling/heating.

\subsubsection*{\textbf{Training Process}} For each of the proposed case studies, RL agents first undergo a Bayesian HyperParameter Optimization (HPO) process with Optuna~\cite{akiba2019optuna} using the reward Eq.~\ref{eq:reward} as the maximization objective over a limited budget of 300 episodes within the training period. The achieved hyperparameters are then used to initialize the actual policy learning process over 1000 training episodes. The weights of the reward function are shared between HPO and policy learning across all case studies, namely $w_1=10.0$ and $w_2=1.0$. These values are meant to fix the scale of additive terms in Eq.~\ref{eq:reward}.

\subsubsection*{\textbf{Rule-Based Controller}} 
The RBC has been designed to address KPIs directly, following the pattern of RL agents' reward (Eq. \ref{eq:reward}). At each step: \emph{(i)} it sets the heat pump power to one of a 4 fixed levels depending on both whether the indoor temperature is within the comfort band and its deviation from the setpoint; \emph{(ii)} selects the source whose temperature is closest to the heat pump target temperature, thus providing the better COP; and \emph{(iii)} when the thermal battery is available, charges or discharges it at a fixed rate depending on whether the indoor temperature is within or outside the comfort band, respectively. The rule parameters (heat pump power levels and battery rates) are tuned by Bayesian optimization with Optuna~\cite{akiba2019optuna}, running 100 trials on each training period with the reward of Eq. \ref{eq:reward} as the maximization objective. The RBC is therefore a tuned deterministic baseline that is evaluated on the same evaluation periods of learning agents.

\subsection{Case Study 1: MSHP Control}
\label{sec:case_study1}

This case study isolates the contribution of multiple thermal sources. The MSHP is the only controlled device: agents control the fraction of nominal heat pump power ($a_t^{\textrm{HP}}$) and select the thermal source ($a_t^{\textrm{S}}$). We compare the full MSHP formulation against two single-source variants of the same heat pump, \emph{air-to-air} and \emph{water-to-air}, in which the source is fixed and the source component $a_t^{\textrm{S}}$ is removed from the action space, within a cooling task where the LivingLab model is placed in Rome\footnote{Rome EPW data available at: \url{https://climate.onebuilding.org/WMO_Region_6_Europe/ITA_Italy/LZ_Lazio/ITA_LZ_Roma-Ciampino.AP.162390_TMYx.2011-2025.zip}} (climate zone D, \cite{ashrae2021fundamentals}). Table \ref{tab:cs1} reports the evaluation metrics achieved by each control agent.

\begin{table*}[t]
\caption{Case Study 1: discomfort (\%), electricity consumption (kWh), and source utilization (S.U., \%) on the evaluation period for the multi-source heat pump (MSHP) and its air-to-air and water-to-air single-source variants. Results are mean and standard deviation over 3 seeds. The best and second-best values of each column are, respectively, in bold and underlined.}
    \centering
    \small
    \begin{tabular}{c||c|c|c|c||c|c||c|c}
        \toprule
         \multirow{3}{*}{\textbf{Method}} & \multicolumn{4}{c||}{\textbf{MSHP}} & \multicolumn{2}{c||}{\textbf{Air-To-Air}} & \multicolumn{2}{c}{\textbf{Water-To-Air}} \\
         & \multirow{2}{*}{\textbf{Discomfort} $\downarrow$} & \multirow{2}{*}{\textbf{Consumption} $\downarrow$} & \multicolumn{2}{c||}{\textbf{S.U.}} & \multirow{2}{*}{\textbf{Discomfort} $\downarrow$} & \multirow{2}{*}{\textbf{Consumption} $\downarrow$} & \multirow{2}{*}{\textbf{Discomfort} $\downarrow$} & \multirow{2}{*}{\textbf{Consumption}$ \downarrow$} \\
         & & & Air & Water & & & \\
         \midrule
         RBC & 9.17 & \textbf{71.28} & 43.30 & 56.70 & 15.00 & \textbf{76.81} & 26.67 & \textbf{75.66} \\
         \midrule
         \multirow{2}{*}{PPO} & \textbf{0.56} & \underline{75.42} & 49.02 & 50.98 & \underline{3.61} & \underline{86.45} & 9.44 & 87.35 \\
         & {\footnotesize ±0.96} & {\footnotesize ±3.39} & {\footnotesize ±4.41} & {\footnotesize ±4.41} & {\footnotesize ±6.25} & {\footnotesize ±7.41} & {\footnotesize ±16.36} & {\footnotesize ±7.59} \\
         \multirow{2}{*}{SAC} & 9.17 & 77.46 & 59.90 & 40.10 & 3.89 & 87.06 & \textbf{3.33} & 78.60 \\
         & {\footnotesize ±1.44} & {\footnotesize ±2.21} & {\footnotesize ±0.82} & {\footnotesize ±0.82} & {\footnotesize ±2.93} & {\footnotesize ±1.23} & {\footnotesize ±3.82} & {\footnotesize ±0.21} \\
         \multirow{2}{*}{TD3} & \underline{1.67} & 76.02 & 52.86 & 47.14 & \textbf{0.28} & 86.66 & \underline{9.44} & \underline{76.14} \\
         & {\footnotesize ±1.44} & {\footnotesize ±3.66} & {\footnotesize ±3.37} & {\footnotesize ±3.37} & {\footnotesize ±0.48} & {\footnotesize ±1.60} & {\footnotesize ±0.48} & {\footnotesize ±0.47} \\
         \bottomrule
    \end{tabular}
    \label{tab:cs1}
\end{table*}

The split between sources is stable across seeds for all learning agents, and no controller collapses onto a single source, which supports treating the source selection as a meaningful control decision. This enables the MSHP to lower its electricity consumption with respect to single-source configurations: it is consistently more efficient than the \emph{air-to-air} device, by 7--13\% across all agents at the cost of higher discomfort (TD3: 1.67\% vs. 0.28\%; SAC: 9.17\% vs. 3.89\%); it consumes 2\%--14\% less electricity than the \emph{water-to-air} configuration, while also lowering discomfort of the two most efficient learning agents (PPO: 0.56\% vs. 9.44; TD3: 1.67 vs. 9.44\%).These results are consistent with a water source that is usually more efficient (it consumes 2\%--12\% less electricity than the air-only device across RBC, SAC and TD3) but less stable to deliver cooling load, since its performance degrades with its usage over time, possibly inducing higher discomfort (PPO: 9.44\% vs. 3.61 with similar consumption levels). The MSHP combines the two profiles: it is the cheapest device and among the two most comfortable.

\begin{figure}
    \centering
    \includegraphics[width=0.95\columnwidth]{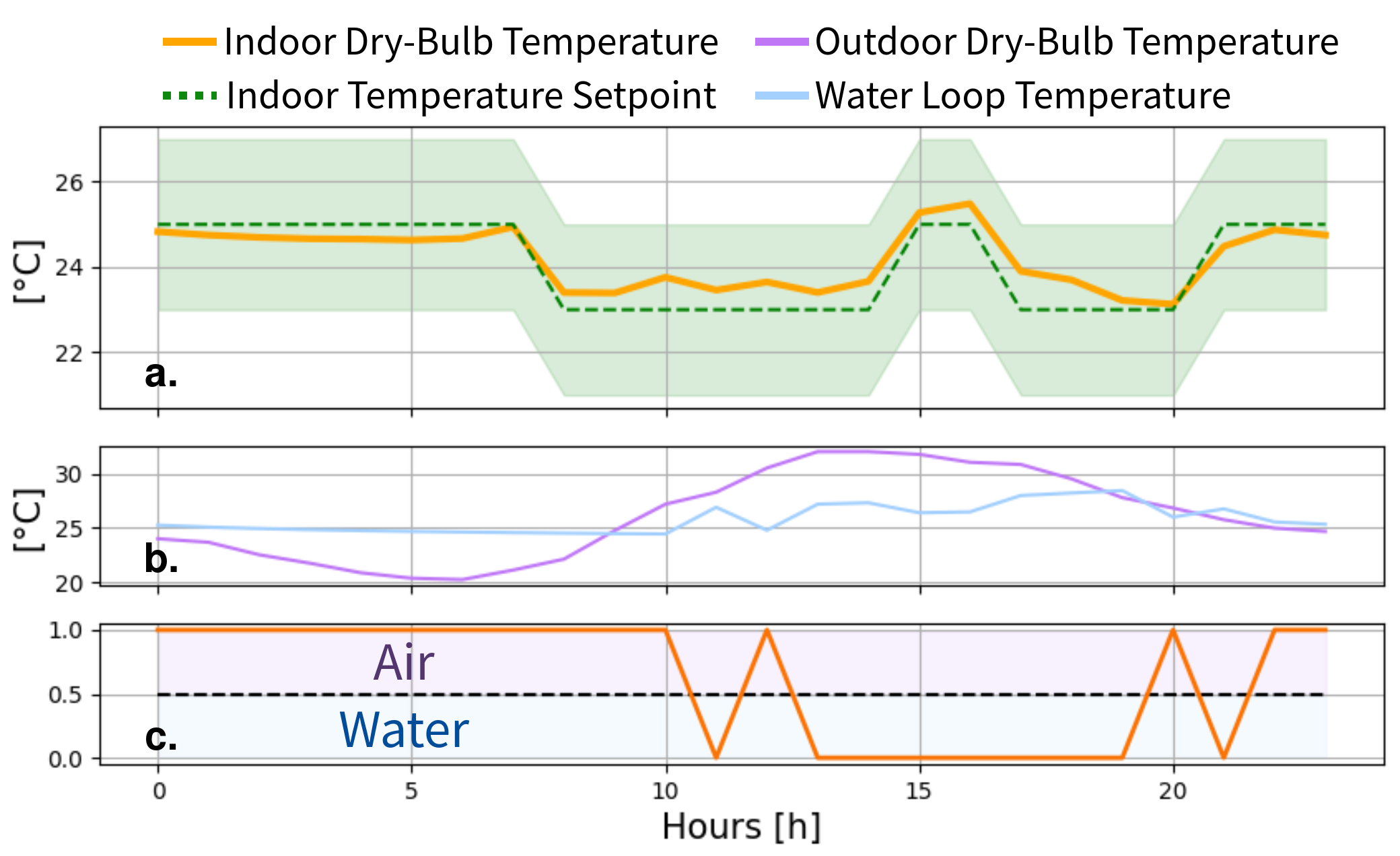}
    \caption{Typical behavior of PPO in controlling the MSHP over one day of the evaluation period: (a) controlled indoor temperature against the setpoint, comfort band ($\Delta T_\mathrm{b}=2^\circ\mathrm{C}$); (b) thermal sources temperatures; (c) Source signal $a_t^S$.}
    \label{fig:ppo_indoor_state}
\end{figure}

RL4BEM successfully shows that the benefit of having multiple sources differs across learning algorithms. PPO gains the most advantage with respect to its single source configurations: it reduces the discomfort from 3.61 (Air-To-Air) and 9.44 (Water-To-Air) to 0.56, and lowers its consumption by 13--14\%. It also achieves the lowest discomfort and with the lowest consumption among learning agents, when controlling the MSHP. An example of PPO's behavior is depicted in Figure \ref{fig:ppo_indoor_state}: it exploits the air source during earlier hours, when its temperature is generally lower than the water source, and does the opposite during daytime hours, while keeping the temperature within the comfort band.

\subsection{Case Study 2: MSHP with Thermal Battery}
\label{sec:case_study2}

This case study adds a thermal battery to the MSHP configuration. Agents now have to control three variables:  the fraction of nominal heat pump power ($a_t^{\textrm{HP}}$), the source ($a_t^{\textrm{S}}$), and the rate at which the battery is charged or discharged ($a_t^{\textrm{Th}}$). We repeat the cooling task of Section \ref{sec:case_study1} with this additional decision and also add an heating task, where the same device and battery operate in heating mode with the Living Lab model being placed in Padua\footnote{Padua EPW data available at: \url{https://climate.onebuilding.org/WMO_Region_6_Europe/ITA_Italy/VN_Veneto/ITA_VN_Padova.AP.160950_TMYx.2011-2025.zip}} (climate zone E, \cite{ashrae2021fundamentals}). Table \ref{tab:cs2} reports the performance achieved by each agent.

\begin{table*}[t]
    \caption{Case Study 2 results: discomfort (\%), electricity consumption (kWh), and source utilization (S.U., \%) on the evaluation period for the cooling and heating tasks. Results are mean and standard deviation over 3 seeds. The best and second-best values of each column are, respectively, in bold and underlined.}
    \centering
    \small
    \begin{tabular}{c||c|c|c|c||c|c|c|c}
        \toprule
         \multirow{3}{*}{\textbf{Method}} & \multicolumn{4}{c||}{\textbf{MSHP} + \textbf{Thermal Battery} (Cooling - Rome)} &\multicolumn{4}{c}{\textbf{MSHP} + \textbf{Thermal Battery} (Heating - Padua)} \\
         & \multirow{2}{*}{\textbf{Discomfort} $\downarrow$} & \multirow{2}{*}{\textbf{Consumption} $\downarrow$} & \multicolumn{2}{c||}{\textbf{S.U.}} & \multirow{2}{*}{\textbf{Discomfort} $\downarrow$} & \multirow{2}{*}{\textbf{Consumption} $\downarrow$} & \multicolumn{2}{c}{\textbf{S.U.}} \\
         & & & Air & Water & & & Air & Water \\
         \midrule
         RBC & 18.33 & \textbf{68.98} & 41.25 & 58.75 & 1.67 & \textbf{138.53} & 0.0 & 100.0 \\
         \midrule
         \multirow{2}{*}{PPO} & \textbf{3.89} & \underline{73.21} & 45.14 & 54.86 & 2.78 & 147.02 & 0.0 & 100.0 \\
         & {\footnotesize ±6.74} & {\footnotesize ±3.19} & {\footnotesize ±3.65} & {\footnotesize ±3.65}& {\footnotesize ±4.81} & {\footnotesize ±0.54} & {\footnotesize ±0.0} & {\footnotesize ±0.0} \\
         \multirow{2}{*}{SAC} & 7.50 & 76.48 & 60.08 & 39.92 & \underline{0.28} & \underline{140.26} & 0.0 & 100.0 \\
         & {\footnotesize ±1.67} & {\footnotesize ±2.54} & {\footnotesize ±1.67} & {\footnotesize ±1.67} & {\footnotesize ±0.48} & {\footnotesize ±1.11} & {\footnotesize ±0.0} & {\footnotesize ±0.0} \\
         \multirow{2}{*}{TD3} & \underline{4.17} & 76.96 & 54.17 & 45.83 & \textbf{0.0} & 145.48 & 0.0 & 100.0 \\
         & {\footnotesize ±1.44} & {\footnotesize ±1.07} & {\footnotesize ±3.28} & {\footnotesize ±3.28} & {\footnotesize ±0.0} & {\footnotesize ±2.38} & {\footnotesize ±0.0} & {\footnotesize ±0.0} \\
         \bottomrule
    \end{tabular}
    \label{tab:cs2}
\end{table*}

Adding the battery has a minor impact on cooling performance. Compared to the MSHP-only configuration (Table \ref{tab:cs1}), electricity consumption moves between $-3$\% and $+1$\% for all controllers and learned agents still lower RBC's discomfort by 59\%--79\%, at an higher consumption level. Source selection is mostly unaffected: the split changes by less than 4 points for each controller, and every algorithm keeps its preference. The framework therefore supports a third control dimension without breaking learning on the cooling task.

In the heating task, all agents achieve a $<3$\% mean discomfort: TD3 achieves null discomfort in all evaluation seeds while consuming $5$\% more electricity than the baseline RBC, with SAC coming second with a stable discomfort of $0.28$\% at a $+1.2$\% and $-4$\% consumption level with respect to the RBC and TD3, respectively. Most notably, every agent draws $100$\% of the thermal energy from the water loop, without variation across seeds. The learning agents thus find the dominant source on their own, without any change to the action space, and the same device model expresses both a time-dependent selection and a constant one. We do not compare metric values with those of the cooling task as the two differ in weather and thermal load. 
\section{Conclusion \& Future Work}
\label{sec:future_work}

This work presented RL4BEM, a modular framework for developing and evaluating Reinforcement Learning-based controllers for Building Energy Management. The results show that RL4BEM supports training and evaluation across different system configurations and weather conditions. By enabling adaptive BEM controllers, RL4BEM contributes to an increasingly important research area with the potential to reduce environmental impact, energy consumption, and operating costs while maintaining occupant comfort.

We want to strengthen the general applicability of RL4BEM by expanding the collection of available energy-management devices to include more diverse renewable energy sources and large-scale plants, such as Photovoltaic systems together with Electrical Energy Storage devices, in addition to a broader coverage of building types and simulation models. Moreover, this work embodies our effort towards real-world deployment of RL policies in intelligent buildings. Firstly, safe RL methods will be evaluated to enforce comfort constraints more effectively and assess their impact on energy consumption. Consequently, sim2real methods, potentially through sim2sim experiments with different building models, will also be investigated. Finally, integration of model analysis and interpretation tools will enable greater depth inspection and transparency of a controller's behavior during task execution.
\section*{Acknowledgments}
We acknowledge financial support from PR Veneto FESR 2021-2027 24729-002238 - SINERGHY

\nocite{*}
\printbibliography

\end{document}